\documentclass[10pt]{article}
\usepackage{arxiv_cslg}

\newcommand{\fleetdesc}{a commercial Northwest Atlantic marine aquaculture fleet}
\newcommand{\regiondesc}{five coastal management regions in the temperate Northwest Atlantic}
\newcommand{\tidedesc}{national hydrographic harmonic tide predictions}

\title{Automated Machine Learning for\\
Time-Series Early Warning Systems:\\
Separating Signal from Mirage Alarms}

\author{%
  \textbf{Frederick von R\"{o}nge}\\
  Independent Researcher, New Brunswick, Canada\\
  {\small \href{https://orcid.org/0009-0001-5768-2140}{ORCID: 0009-0001-5768-2140} $\cdot$ \url{https://frederick.vonronge.com}}
}

\date{December 2026}

\begin{document}
\maketitle

\begin{abstract}
Operational early-warning systems must forecast rare, high-consequence regime transitions from multi-site longitudinal panels under strict false-alarm budgets. Although chronological train-test splits are widely treated as sufficient protection against look-ahead bias, multi-table operational pipelines routinely violate decision-time filtration measurability ($\mathcal{F}_{s,t-h}$), particularly during rapid iterative or automated model search. We conduct a forensic audit and causal re-benchmarking across fourteen development rounds and six machine learning paradigms (spatiotemporal gradient-boosted decision trees, multi-specialist simplex ensembles, automated feature-search boosters, slope-specialist stacks, hybrid state-space stacks, and graph/sequence neural networks) built over a $6.8$-year, $72$-site, $23{,}589$-site-week marine production panel with $131{,}799$ operational log records, paired with an open-source synthetic benchmark (\textsc{SynthFleet-72}). First, we formalize seven operational early-warning pathologies that survive chronological splitting and standard unit tests, revealing a \emph{two-sided audit bias}: subtle measurability violations (target-period denominator shrinkage, reactive-as-scheduled interventions, silent legacy-feature concatenation, ex-post quantile alarm calibration, and ongoing-episode persistence contamination) inflate tree and meta-ensemble scores, while silent implementation defects (zero-gradient single-step neural ODEs, unmasked inactive units, holdout aggregation scale breaks, and curriculum evaluation mismatches) starve neural baselines. Second, we introduce \textsc{TEP-Audit}, a four-stage programmatic verification protocol combining dense multi-offset correlation, deseasonalized anomaly screening, sparse shock support-containment checks, and raw-table cutoff perturbation, flagging $2.5\%$ to $34.4\%$ leaking features across all seven pre-audit pipeline stages and $0.0\%$ post-remediation. Third, under unified zero-leak rescoring on uncensored opening-stock outbreak onsets ($N=46$), spatiotemporal lag-climatology GBDT (\texttt{ST-Panel-GBDT}) achieves $54.3\%$ recall at matched $5.0\%$ false alarms versus $32.6\%$ for persistence (McNemar $p=0.021$, $\operatorname{pAUC}_{[0.01,0.10]} = 0.525$ vs.\ $0.327$), driven by $16$-week lag-climatology context, native missingness routing on storm-skipped inspections, and $5\text{--}20\text{ km}$ spatial contagion verified via within-week spatial permutation.
\end{abstract}

\section{Introduction}
\label{sec:intro}

Forecasting rare, abrupt regime transitions across longitudinal sensor or facility fleets is a central challenge in machine learning, with high-stakes applications in intensive-care sepsis early warning, industrial predictive maintenance, power-grid stability, wildfire ignition, and biological production monitoring. Unlike stationary point-regression benchmarks, operational early warning is governed by asymmetric decision constraints. Operators require alerts specifically for \emph{new transition onsets}, when a previously calm unit crosses into an acute crisis state at lead time $h \ge 1$, subject to a strict false-alarm ceiling $\alpha \in [0.03, 0.05]$ on calm unit-periods so that field teams do not succumb to alarm fatigue.

Standard forecasting methodology treats chronological train-test splitting (training on periods $t \le t_{\text{split}}$ and evaluating on $t > t_{\text{split}}$) as the primary safeguard against temporal look-ahead bias \cite{tashman2000outofsample,bergmeir2012crossval}. However, real-world operational pipelines rarely ingest a single immutable matrix. Instead, they continuously join census ledgers, reactive intervention logs, environmental telemetry, and spatial neighbor summaries across dozens of iterative modeling rounds. When human researchers or automated search harnesses select aggressively for headline recall on rare events \cite{dwork2015reusable}, subtle violations of decision-time measurability enjoy a powerful evolutionary selection advantage, while silent bugs that degrade baseline competitors face no symmetric pressure toward discovery.

We study this phenomenon systematically using the complete six-month, fourteen-round development archive of an early-warning initiative on \fleetdesc{} ($72$ marine sea-cage sites, $23{,}589$ site-weeks from 2020 through 2026, and $131{,}799$ raw operational log rows), complemented by a standalone open-source benchmark (\textsc{SynthFleet-72}) released with this paper. Prior to our forensic audit, six distinct modeling paradigms reported apparent breakthroughs reaching $55\%$ to $86\%$ recall. Auditing the underlying feature tensors, denominator formulas, threshold calibrators, and PyTorch computational graphs revealed that every pre-audit pipeline contained subtle leakage or scoring distortions, whereas deep sequence and graph baselines were simultaneously crippled by silent implementation defects.

Our contributions are fourfold:
\begin{enumerate}[leftmargin=18pt,itemsep=2pt,topsep=2pt]
  \item \textbf{Filtration Formalism and Two-Sided Audit Taxonomy (Section~\ref{sec:taxonomy}):} Formalizing longitudinal feature construction over relational event logs with separate occurrence and booking timestamps, we categorize seven recurring pathologies that survive chronological splitting and shape-based unit tests: five filtration-measurability violations, adaptive post-processing overfitting, and asymmetric neural baseline starvation.
  \item \textbf{TEP-Audit Verification Protocol and Open SynthFleet-72 Benchmark (Section~\ref{sec:tepaudit}):} We introduce a four-stage, schema-agnostic verification algorithm combining BLAS multi-offset reference matching, deseasonalized environmental anomaly screening, sparse shock containment and innovation-jump tests, and raw-table cutoff perturbation. Across seven production pipeline stages ($P \in [32, 986]$ audited inputs), \textsc{TEP-Audit} flags $11/32$ ($34.4\%$) to $56/975$ ($5.7\%$) leaking columns pre-audit and verifies $0$ failures post-fix; on our open $72$-site \textsc{SynthFleet-72} benchmark, it achieves $100\%$ sensitivity across planted leaks (including subtle $5\%$ target-period stock blends) with $0$ false positives.
  \item \textbf{Fair Multi-Family Causal Rescoring (Section~\ref{sec:rescore}):} Re-evaluating all six model families under zero-leak features, true opening-stock denominators, matched false-alarm operating points, and threshold-free $\operatorname{pAUC}_{[0.01,0.10]}$ resolves operating-point confounds and cold-start artifacts. Multi-specialist simplex search and slope-specialist stacks yield no statistically significant out-of-sample catch advantage over their base learners or persistence, whereas de-leaked spatiotemporal panel boosting (\texttt{ST-Panel-GBDT}) reaches $54.3\%$ recall ($25/46$) vs.\ $32.6\%$ ($15/46$) for persistence at matched $5.0\%$ false alarms ($p = 0.021$).
  \item \textbf{Constructive Spatiotemporal Laws Under Historical and Zero-Leak Verification (Section~\ref{sec:constructive}):} Distinguishing historical development regimes from strict zero-leak walk-forward verification ($0/986$ \textsc{TEP-Audit} failures), we establish (i) history-window invariance ($W \in [3, 30]$ weeks) paired with steep horizon decay ($h = 1 \to 4$) and $8.1\times$ persistence lift on top-20 catastrophic outbreaks ($80.5\%$ vs.\ $10.0\%$), (ii) storm-driven collection-lag aliasing ($3.09\times$ onset lift after zero-death weeks) and native-\texttt{NaN} advantage in depth-wise vs.\ oblivious trees, (iii) local $5\text{ km}$ and $20\text{ km}$ contagion confirmed by within-week spatial permutation ($\Delta\operatorname{pAUC} = -0.0118$, $95\%$ CI $[-0.0192, -0.0050]$ under zero-leak rescoring), and (iv) multi-horizon WAPE gains ($-13.6\%$ vs.\ recursive rollout) once neural baseline bugs are repaired.
\end{enumerate}

\subsection{Related Work}
\label{sec:related}

\paragraph{Data Leakage and Benchmark Mirages.}
Kaufman et al.\ \cite{kaufman2012leakage} formalized target and feature leakage in static data mining, and Kapoor and Narayanan \cite{kapoor2023leakage} cataloged widespread preprocessing and split leakage across scientific ML studies. In time-series anomaly detection, Wu and Keogh \cite{wu2023current} demonstrated that flawed benchmark datasets and point-adjusted scoring metrics create pervasive illusions of algorithmic progress, where trivial one-line baselines match complex deep architectures; analogously, Kowal et al.\ \cite{kowal2025static} showed that deep spatiotemporal benchmarks routinely reward static cues over genuine multi-step temporal dynamics. Our work extends these critiques to multi-table longitudinal early warning, showing how ongoing-episode persistence, denominator shrinkage, reactive operational logs, and asymmetric baseline bugs interact across iterative research campaigns \cite{dwork2015reusable}.

\paragraph{Time-Series Cross-Validation and Multi-Way Inference.}
Forecasting evaluation under serial dependence requires out-of-sample rolling origin protocols \cite{tashman2000outofsample,bergmeir2012crossval} and $hv$-block cross-validation with explicit temporal embargoes matching feature memory and target horizons \cite{burman1994hvblock,racine2000hvblock}. When spatial units experience shared environmental shocks, inference must account for both serial within-unit dependence and cross-sectional correlation via multi-way cluster-robust variance estimators \cite{cameron2011multiway} and finite-cluster adjustments \cite{mackinnon2023cluster}.

\paragraph{Tabular Trees vs.\ Deep Learning, Missingness, and Domain Risk.}
Grinsztajn et al.\ \cite{grinsztajn2022why} showed that gradient-boosted decision trees \cite{chen2016xgboost,ke2017lightgbm,prokhorenkova2018catboost} outperform deep networks on irregular tabular functions due to axis-aligned split invariance and robustness to uninformative features. When missingness is informative rather than missing completely at random \cite{rubin1976inference}, learned default branch routing in trees exploits missingness indicators directly \cite{twala2008good,josse2024consistency}. In marine aquaculture epidemiology, baseline mortality and acute sea-lice delousing losses are governed by thermal, hypoxic, and mechanical handling stressors \cite{overton2019delousing,oliveira2021salmon}, motivating strict separation between observational early warning and doubly robust counterfactual intervention estimation \cite{robins1994estimation,chernozhukov2018dml}.

\section{Filtration Formulation and Spatiotemporal Fleet Testbed}
\label{sec:problem}

\subsection{Decision-Time Filtrations and Onset-Masked Transitions}
Consider a longitudinal panel of $S$ spatial units indexed by $s \in \{1, \dots, S\}$ observed over discrete weekly periods $t \in \{1, \dots, T_{\max}\}$. Raw operational data arrive as a relational event log $\mathcal{D} = \{(m, s, \tau_{\text{ev}}, \tau_{\text{book}}, v)\}$, where $m \in \{1,\dots,M\}$ indexes the source series, $\tau_{\text{ev}}$ denotes the physical period in which an event or measurement occurs, $\tau_{\text{book}}$ denotes the immutable observability timestamp at which record $v$ enters the information set (with $\tau_{\text{book}} \ge \tau_{\text{ev}}$ for realized physical measurements and unbooked reactive logs, setting $\tau_{\text{book}} \leftarrow \tau_{\text{ev}}$ when prior booking provenance is absent, whereas genuinely pre-committed plan intents satisfy $\tau_{\text{book}} < \tau_{\text{ev}}$), and census quantities $(N_{s,t}, d_{s,t})$ record end-of-week live stock and period mortality count.

For a forecast issued at decision week $a = t - h$ targeting week $t$ at lead time $h \ge 1$, the \emph{decision-time filtration} is the $\sigma$-algebra generated exclusively by records observable at or before $a$:
\begin{equation}
  \mathcal{F}_{s,a} = \sigma\Bigl(\bigl\{(m, s', \tau_{\text{ev}}, \tau_{\text{book}}, v) \in \mathcal{D} : \tau_{\text{book}} \le a \bigr\} \cup \mathcal{C}_{\text{static}}\Bigr),
  \label{eq:filtration}
\end{equation}
where $\mathcal{C}_{\text{static}}$ contains deterministic calendar/astronomical functions and historical climatologies fitted strictly prior to the evaluation era. Any feature, scaling statistic, eligibility filter, rate conversion denominator, or alarm threshold used at $(s, t)$ must be $\mathcal{F}_{s,t-h}$-measurable.

\paragraph{Ground-Truth Opening Stock vs.\ Causal Prediction Conversion.}
During target week $t$, live fish count changes due to mortalities $d_{s,t}$, harvests, or transfers. Defining ground-truth daily mortality rate (\%/day) purely via end-of-week closing stock $N_{s,t} + d_{s,t}$ distorts harvest-out weeks: when a calm pen is harvested to $N_{s,t} = 0$ after suffering $23$ routine deaths out of $40{,}000$ fish, $100 \cdot d_{s,t} / (7(N_{s,t} + d_{s,t}))$ evaluates to $14.29\%/\text{day}$ ($100\%/\text{week}$), fabricating a catastrophic outbreak. True realized population at risk in week $t$ is $N^{\text{open}}_{s,t} = \max(N_{s,t-1},\, N_{s,t} + d_{s,t})$, giving realized ground-truth daily mortality rate:
\begin{equation}
  r^{\text{open}}_{s,t} = \frac{100}{7} \cdot \frac{d_{s,t}}{\max\bigl(N_{s,t-1},\; N_{s,t} + d_{s,t}\bigr)}, \qquad
  \hat{r}_{s,t} = \frac{100}{7} \cdot \frac{\hat{d}_{s,t}}{N_{s,a}},
  \label{eq:daily_rate}
\end{equation}
where a count predictor $\hat{d}_{s,t} \in \mathcal{F}_{s,a}$ converts to predicted rate $\hat{r}_{s,t}$ strictly via decision-week stock $N_{s,a}$ ($a = t - h$). An \emph{outbreak onset} at $(s, t)$ is a transition from a calm decision-week state ($r^{\text{open}}_{s,a} < \tau$) to an acute elevated state ($r^{\text{open}}_{s,t} \ge \tau$), with operational threshold $\tau = 0.10\%/\text{day}$ ($0.70\%/\text{week}$), severe threshold $\tau_{\text{sev}} = 0.50\%/\text{day}$, minimum stocked pen threshold $N_{\min} = 8{,}000$ fish, and prior reporting-interval bound $\Delta_{\text{rep}}(s, a) \le 10$ days:
\begin{equation}
  \mathcal{E}_{h} = \bigl\{(s, t) : N_{s,t-h} \ge N_{\min},\; \Delta_{\text{rep}}(s, t-h) \le 10,\; r^{\text{open}}_{s,t-h} < \tau \bigr\}, \qquad
  Y_{s,t} = \mathbb{I}\bigl[r^{\text{open}}_{s,t} \ge \tau\bigr].
  \label{eq:onset_domain}
\end{equation}

\subsection{Causal Alarm Calibration, Embargoed Partial AUC, and Multi-Way Inference}
Given risk scores $\hat{s}_{s,t} \in \mathcal{F}_{s,t-h}$ produced by walk-forward models refitted annually on prior years ($\operatorname{year}(u) < \text{yr}$), operational binary alerts fire when $\hat{s}_{s,t} \ge \hat{q}_{1-\alpha}(\text{yr})$, calibrated strictly on prior-year calm onset-eligible site-weeks:
\begin{equation}
  \hat{q}_{1-\alpha}(\text{yr}) = \operatorname{Quantile}_{1-\alpha}\Bigl\{\hat{s}_{s,u} : (s, u) \in \mathcal{E}_{h},\; \operatorname{year}(u) < \text{yr},\; Y_{s,u} = 0\Bigr\},
  \label{eq:prior_quantile}
\end{equation}
at nominal false-alarm budget $\alpha = 0.05$. Because finite-sample quantile thresholds can yield different realized test false-alarm rates across model families, we pair prior-year threshold recall with (i) \emph{alarm-matched recall} at exact $2.5\%$ and $5.0\%$ test false-positive rates (FPR) and (ii) threshold-free normalized partial ROC area over $\text{FPR} \in [0.01, 0.10]$ \cite{mcclish1989pauc}:
\begin{equation}
  \operatorname{pAUC}_{[0.01, 0.10]} = \frac{1}{0.09} \int_{0.01}^{0.10} \operatorname{TPR}(u)\,du, \qquad
  \operatorname{bpAUC}_{Lw} = \frac{\sum_{b} w_b \operatorname{pAUC}_{[0.01,0.10]}(\mathcal{B}_b)}{\sum_{b} w_b},
  \label{eq:pauc}
\end{equation}
whose uniform-random expectation is $\frac{1}{0.09}\int_{0.01}^{0.10} u\,du = 0.055$ ($1.000$ for an ideal ranker), with rolling block weights $w_b$ equal to the onset count in each contiguous $L$-week block $\mathcal{B}_b$ ($L \in \{12, 16\}$). Following $hv$-block cross-validation theory \cite{burman1994hvblock,racine2000hvblock}, rolling tuning folds $[t_0, t_1]$ with $W_{\text{past}} = 16$ historical lags and $W_{\text{fut}} = 6$ forward climatology slots enforce asymmetric embargoes of $6$ weeks before $t_0$ and $16$ weeks after $t_1$.

To account for persistent within-site serial correlation and shared regional weather shocks, we report $2{,}000$-draw whole-site cluster bootstrap $95\%$ confidence intervals ($G_{\text{site}} = 58\text{--}71$ sites), exact two-sided McNemar discordant-pair tests on binary holdout catches, and two-way Cameron-Gelbach-Miller (CGM) variance estimates \cite{cameron2011multiway} with positive-semidefinite clamping $\widehat{V}_{\text{CGM}}^{+} = \max(\widehat{V}_{\text{site}} + \widehat{V}_{\text{block}} - \widehat{V}_{\text{site}\times\text{block}},\, 0)$ and Student-$t(G_{\min}-1)$ critical values, where $G_{\min} = \min(G_{\text{site}}, G_{\text{block}})$ \cite{mackinnon2023cluster}. As MacKinnon et al.\ \cite{mackinnon2023cluster} establish, two-way asymptotic intervals are well-behaved on multi-year windows ($G_{\text{block}} = 14\text{--}19$ calendar blocks) whereas single-year holdouts contain only $G_{\text{block}} = 3\text{--}4$ blocks, making site-cluster bootstrap and exact paired McNemar tests the appropriate single-year tools.

\subsection{Empirical Fleet Testbed, Evaluation Windows, and Data Forensics}
The empirical dataset spans $72$ marine Atlantic salmon sea-cage sites across \regiondesc{} from 2020-W01 through 2026-W46 ($71$ active sites with $\ge 20$ stocked weeks, totaling $23{,}589$ site-weeks in SQLite):
\begin{itemize}[leftmargin=16pt,itemsep=2pt,topsep=2pt]
  \item \textbf{Census, Feed, and Cause-Specific Mortality:} $37{,}144$ cohort-week mortality records across $25$ causes ($9.3\%$ acute delousing mortality, $16.8\%$ unspecified, plus infectious, environmental, predator, and handling causes), weekly closing counts, average fish weight, biomass, and feed mass.
  \item \textbf{Operational Interventions:} $131{,}799$ raw timestamped log rows ($131{,}792$ parsed records: $80{,}993$ anesthetic/sampling baths, $48{,}887$ thermal, mechanical, peroxide, azamethiphos, and in-feed delousing operations, $852$ antibacterial courses, and inter-site stock transfers).
  \item \textbf{Oceanographic, Atmospheric, and Tidal Series:} $24{,}037$ multi-depth dissolved-oxygen profiles ($1, 5, 10, 15\text{ m}$), daily meteorological series (1991--2026), daily $0.25^{\circ}$ satellite sea-surface temperature from NOAA OISST v2.1 \cite{huang2021oisst} ($r = 0.971$, $\text{MAE} = 0.75\,^{\circ}\text{C}$ across $1{,}970$ in-pen site-weeks at $62$ sites), historical day-of-year climatologies (1991--2020 for panel slots; 1991--2019 for floor replacement), and \tidedesc{}.
\end{itemize}

\paragraph{Evaluation Windows.}
Three nested chronological evaluation windows appear across the fourteen-round archive and are kept strictly distinct in our tables: (i) the \emph{Unified 40-Week Chronological Holdout} (\texttt{2026/07..2026/46}, $1{,}661$ common stocked site-weeks across all clean models, $N=46$ uncensored opening-stock onsets), paired with the preceding \emph{Pick Window} (\texttt{2022/01..2026/06}); (ii) the \emph{6-Year Walk-Forward Severe Benchmark} (2021--2026, $N=96$ quiet-to-severe $\ge 2.0\%/\text{week}$ jumps, with 2021--2024 Selection $N=71$ and 2025--2026 Lockbox $N=25$); and (iii) the \emph{Full-2026 Severe Daily Benchmark} ($\ge 0.50\%/\text{day}$, $N=50$ elevated severe weeks).

Pre-modeling ingestion audits uncovered four physical data bugs: $26$ sites mapped to a placeholder coordinate plus sign/hemisphere errors displacing sites by $899\text{--}5{,}336\text{ km}$ ($+2.6\text{ to }15\,^{\circ}\text{C}$ SST bias); summing $\sum_c d_{s,t,c}^{1/3}$ across cause rows rather than $(\sum_c d_{s,t,c})^{1/3}$; \texttt{\%Y/\%W} vs.\ ISO \texttt{\%G/\%V} string joins misaligning $46.6\%$ of weather rows by one week; and a mis-anchored lunar epoch ($r = -0.36$ with spring-neap tide range). Fixing all GPS coordinates shifted 20-seed panel recall by only $-2.9$ historical and $+1.5$ holdout catches, foreshadowing Section~\ref{sec:constructive}'s finding that synoptic weather precision is not the primary 1-week bottleneck.

\section{Taxonomy of Two-Sided Operational Audit Bias}
\label{sec:taxonomy}

Across fourteen development rounds, seven systematic pathologies survived chronological train-test splitting and standard unit tests. Pathologies 1--5 violate $\mathcal{F}_{s,t-h}$-measurability (Eq.~\ref{eq:filtration}), Pathology 6 reflects adaptive search overfitting, and Pathology 7 reflects asymmetric baseline starvation.

\begin{pathology}[Target-Period Denominator Shrinkage and Future Closeout Censoring]
Converting $\mathcal{F}_{s,t-1}$-measurable death predictions $\hat{d}_{s,t}$ into rates via end-of-target-week stock $N_{s,t}$ ($\hat{r}_{s,t} = \frac{100}{7}\hat{d}_{s,t}/N_{s,t}$) violates $\mathcal{F}_{s,t-1}$ whenever mid-week harvests or die-offs shrink $N_{s,t}$, inflating $\hat{r}_{s,t}$ by $N_{s,t-1}/N_{s,t} > 1$ precisely during crises. Simultaneously, legacy scoring applied a post-hoc closeout mask (\texttt{set\_aside\_keys}) inspecting five future weeks ($N_{s,t+1:t+5} \le 0$) to censor end-of-cycle starts ($88.9\%$ pre-fix vs.\ $50.0\%$ post-fix recall on censored starts), while dividing ground-truth deaths by $N_{s,t} + d_{s,t}$ fabricated $11$ fake $\ge 0.10\%/\text{day}$ holdout onsets on routine harvest-outs (including three $N_{s,t}=0$ weeks with $23\text{--}72$ deaths scored as $14.29\%/\text{day}$ vs.\ true $0.013\text{--}0.054\%/\text{day}$ under Eq.~\ref{eq:daily_rate}).
\end{pathology}

\begin{pathology}[Reactive-as-Scheduled Intervention Leakage ($\tau_{\text{book}}$ Omission)]
Operational logs record intervention start dates $\tau_{\text{ev}}$ without immutable prior booking timestamps $\tau_{\text{book}} \le t-h$. Treating week-$t$ or $t+1$ antibiotics, medicated feed, chemical/thermal delousing, or harvest wellboat visits as ``planned schedules'' (\texttt{sched\_*\_wk}, \texttt{EV\_FUTURE=2}) leaks reactive crisis management into $\hat{s}_{s,t}$. One engineered feature (\texttt{sched\_closeout\_window}) explicitly called \texttt{shift(-1..-3)} on closing weeks, peeking $1\text{--}3$ weeks ahead.
\end{pathology}

\begin{pathology}[Silent Legacy-Feature Concatenation and No-Op Forecast Flags]
When modular pipelines mask future covariates in a new tensor while horizontally concatenating a legacy baseline matrix, unlagged columns slip through silently. In Rounds 3--13, the $41 \times 22$ spatiotemporal panel substituted 1991--2020 climatology into future slots, but \texttt{np.hstack} appended $73$ legacy floor columns containing $31$ realized week-$t$ weather and SST series. Similarly, in the \texttt{DualHead-GRU} benchmark \cite{cho2014gru}, CLI option \texttt{--weather-mode forecast} lacked a conditional branch in data loading, silently executing the realized week-$t$ weather path.
\end{pathology}

\begin{pathology}[Ex-Post Quantile Calibration and Within-Year Rank Flattening]
Setting $\tilde{q}_{0.95}(\text{yr})$ from calm weeks inside test year $\text{yr}$ itself violates $\mathcal{F}_{s,t-h}$ and inflates Lockbox recall ($14/25 \to 12/25$ when replaced by prior-year Eq.~\ref{eq:prior_quantile} on raw ensemble scores), while tuning thresholds directly on pooled 2025--2026 Lockbox weeks inflated \texttt{Slope-Spec-GBDT}. Conversely, percentile-ranking predictions within each test year before seed averaging erased inter-annual risk variation, losing $-15.7$ catches ($95\%$ CI $[-24.7, -6.3]$).
\end{pathology}

\begin{pathology}[Ongoing-Episode Persistence Contamination]
Scoring recall over all elevated weeks $\{r_{s,t} \ge \tau\}$ rather than onset-masked $\mathcal{E}_1$ conflates early warning with outbreak continuation \cite{wu2023current}. Because multi-week crises autocorrelate strongly, trivial persistence ($\hat{r}_{s,t} = r_{s,t-1}$) achieves $94/120$ ($78.3\%$) vs.\ \texttt{Slope-Spec-GBDT}'s $95/120$ ($79.2\%$) on $\ge 2\%/\text{week}$ Lockbox spikes and $41/50$ ($82.0\%$) vs.\ \texttt{DualHead-GRU}'s $38/50$ ($76.0\%$) on $\ge 0.50\%/\text{day}$ severe weeks (Figure~\ref{fig:rescore}b). Conversely, omitting onset masking caused $50\%\text{--}54\%$ of early-round false alarms to land on immediate post-spike recovery weeks.
\end{pathology}

\begin{pathology}[Search Overfitting, Optional Stopping, and Named Gates]
High-throughput post-processing amplifies finite-sample variance on rare events \cite{dwork2015reusable}: (i) sweeping $>250{,}000$ weight vectors on 2021--2024 selection folds lifted \texttt{Simplex-6-Ensemble} by $+14$ catches in-sample ($27/71 \to 41/71$) but $+0$ on Lockbox probability catches ($13/25$ vs.\ $13/25$) with unnormalized weights summing to $1.35$; (ii) continuing sequential 20-seed batch testing after only $1/3$ initial batches cleared zero inflated confirmation rates while repeatedly reading the 40-week holdout; and (iii) hand-crafting override gates around named 2025--2026 Lockbox sites improved visual showcase charts while reducing aggregate Lockbox catches ($99/120 \to 95/120$).
\end{pathology}

\begin{pathology}[Asymmetric Deep-Learning Baseline Starvation]
While Pathologies 1--6 flattered tree ensembles, auditing all $22$ neural modules in the repository uncovered seven silent implementation bugs that crippled deep competitors:
(a) passing \texttt{steps=1} to \texttt{odeint} at \texttt{horizon=1} executed zero calls to $\mathrm{d}y/\mathrm{d}t$, leaving Neural ODE \cite{chen2018neuralode} and physics tensors bit-exact frozen across $200$ epochs ($g_{\text{phys}} = 0.500 \pm 0.000$);
(b) calling \texttt{nn.GRU} on \texttt{rhythm.unsqueeze(1)} ($L=1$) eliminated temporal recurrence;
(c) removing \texttt{stock\_lim\_future\_seq} turned fallow masking into dead code, weighting $31.0\%$ of training ($5{,}731/18{,}460$) and $40.8\%$ of validation ($1{,}507/3{,}692$) empty cages at $2.52\times$ in the loss;
(d) averaging daily 2026 weather rows instead of summing weekly totals caused a $6\text{--}8\times$ holdout covariate collapse (precipitation $20.35 \to 2.59\text{ mm}$, $0.13\times$; solar energy $81.13 \to 13.54\text{ MJ/m}^2$, $0.17\times$; Figure~\ref{fig:crippling}b);
(e) unclipped zero-biomass division produced feed-intensity outliers of $75{,}846$ (median $0.022$);
(f) a $20\times$ target-scale bug in diffusion validation selected overpredicting checkpoints while boolean \texttt{(probs >= 0.5).float()} zeroed false-alarm gradients; and
(g) evaluating curriculum-trained \texttt{Curr-Harmonic-GAT} \cite{velickovic2018gat} checkpoints (best at epochs $2\text{--}5$) with default \texttt{eval\_epoch=9999} activated untrained Stage-3 graph weights, degrading 2026 WAPE from $0.703$ (beating persistence's $0.712$) to $0.910$.
\end{pathology}

\begin{figure}[t]
  \centering
  \includegraphics[width=\textwidth]{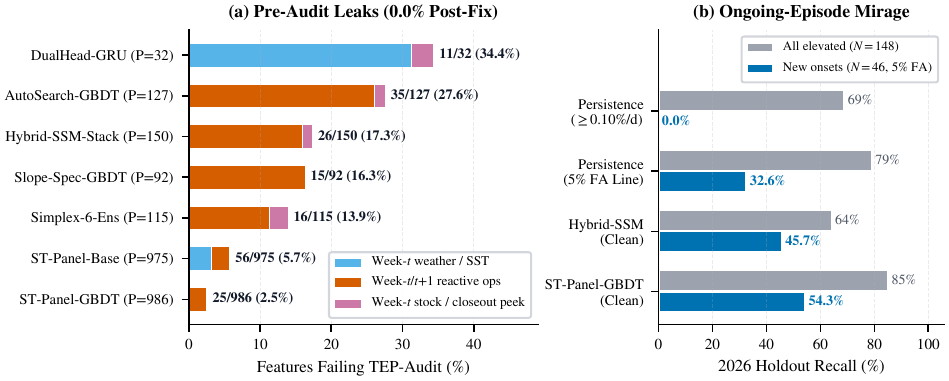}
  \caption{\textbf{Programmatic leakage audit and ongoing-episode persistence mirage.} \textbf{(a)} Percentage and count of engineered inputs failing \textsc{TEP-Audit} across all seven pre-audit pipeline stages, stratified by leak mechanism; all seven remediated pipelines achieve $0.0\%$ failures. \textbf{(b)} Recall on all elevated weeks ($N=148$, gray) vs.\ uncensored true new onsets ($N=46$, blue, matched $5\%$ FA) on the unified 40-week 2026 holdout: unmasked scoring lets trivial persistence reach $69\%\text{--}79\%$.}
  \label{fig:audit}
\end{figure}

\section{TEP-Audit Verification and Open SynthFleet-72 Benchmark}
\label{sec:tepaudit}

\subsection{Four-Stage Programmatic Verification Protocol}
Name-based unit tests (asserting \texttt{"lag1"} or \texttt{"sched\_"} substrings) miss Pathologies 1--3 whenever mis-indexed shifts or reactive logs carry benign column names. We therefore enforce \textsc{TEP-Audit} (Algorithm~1), which verifies $\mathcal{F}_{s,t-h}$-measurability directly on the final feature matrix $X \in \mathbb{R}^{n_{\text{obs}} \times P}$ before model fitting.

Constructing and caching the dense 3D reference grid $\mathcal{R} \in \mathbb{R}^{S \times T_{\text{grid}} \times M}$ costs $O(S T_{\text{grid}} M)$ once ($\approx 2.3\text{ s}$) and enables $O(1)$ per-row offset indexing; vectorized BLAS screening across $P$ features, $M$ reference series, and $|\mathcal{K}|$ offsets runs in $O(n_{\text{obs}} P M |\mathcal{K}|)$ time ($0.4\text{ s}$ warm on $P=986$ columns). When a pipeline builder callback $\operatorname{Build}(\cdot)$ is supplied for Stage~4 across $|\mathcal{C}|$ cutoffs, total runtime adds $O(|\mathcal{C}| \cdot T_{\text{build}})$. Crucially, Stage~1's per-series causal margin $\delta_1 = 0.02$ prevents false positives on strongly autocorrelated state lags ($N_{s,t-1}$ vs.\ $N_{s,t}$), which in turn means subtle continuous blends such as $0.95 N_{s,t-1} + 0.05 N_{s,t}$ (whose lag-$1$ correlation exceeds $0.999$) require Stage~4 raw-table cutoff perturbation rather than Stage~1 correlation alone.

\begin{table}[t]
\centering
\small
\renewcommand{\arraystretch}{1.10}
\begin{tabular}{p{0.97\textwidth}}
\toprule
\textbf{Algorithm 1: TEP-Audit Four-Stage Temporal Measurability Verification}\\
\midrule
\textbf{Input:} Design matrix $X \in \mathbb{R}^{n_{\text{obs}} \times P}$ aligned to keys $(s_i, t_i)$; lead time $h \ge 1$; dense reference tensor $\mathcal{R} \in \mathbb{R}^{S \times T_{\text{grid}} \times M}$ partitioned into state/stock $\mathcal{M}_{\text{st}}$, closeout $\mathcal{M}_{\text{cl}}$, intervention $\mathcal{M}_{\text{tx}}$, and environment $\mathcal{M}_{\text{wx}}$; offsets $\mathcal{K} = \{-4,\dots,+3\}$, $\mathcal{K}_{\text{wx}} = \{-2,-1,0,+1\}$; optional raw-table builder $\operatorname{Build}(\cdot)$ and cutoffs $\mathcal{C}$.\\
\textbf{Stage 1 (State, Closeout, \& Intervention Offset Screen):} Slice $r^{(m,k)}_i = \mathcal{R}[s_i, t_i + k, m]$ for $m \in \mathcal{M}_{\text{st}} \cup \mathcal{M}_{\text{cl}} \cup \mathcal{M}_{\text{tx}}$ and $k \in \mathcal{K}$. Pre-screen standardized dot products $|r_{\text{BLAS}}| \ge 0.40$; compute non-zero exact-match share, within-site constant-multiple log-ratio share ($|\log|x_i| - \log|r_i| - \bar{\ell}_{s_i}| < 0.01$), and exact Pearson $|r|$ (retained if $\ge 0.90$) to form $A_j(m,k)$. Flag \textbf{FAIL} if $\max_{k > -h} A_j(m,k) \ge 0.88$ and $\max_{k > -h} A_j(m,k) > \max_{k \le -h} A_j(m,k) + 0.02$.\\
\textbf{Stage 2 (Deseasonalized Environmental Anomaly Screen):} Subtract $(\text{site}, \text{week-of-year})$ means from $X$ and $\mathcal{M}_{\text{wx}}$ across $k \in \mathcal{K}_{\text{wx}}$. If $\sigma_{\text{anom}}(X_{\cdot,j}) / \sigma_{\text{tot}}(X_{\cdot,j}) > 0.045$ (exempting static climatologies), compute anomaly correlation $A^{\text{wx}}_j(m,k)$ (and raw exact match $\ge 0.92$). Flag \textbf{FAIL} if $\max_{k > -h} A^{\text{wx}}_j(m,k) \ge 0.52$ and exceeds $\max_{k \le -h} A^{\text{wx}}_j(m,k) + 0.025$.\\
\textbf{Stage 3 (Quiet-Prior Shock Containment \& Innovation Jump):} For $m \in \mathcal{M}_{\text{tx}} \cup \mathcal{M}_{\text{cl}}$ and $k \in \{0,\dots,3\}$ ($k > -h$) on quiet-prior rows ($r^{(m,-h)}_i \le 0$ with shock rate $p_0 \in (0.001, 0.45]$), flag \textbf{FAIL} if active support precision $\Pr(r^{(m,k)} > 0 \mid |X_{\cdot,j}| > 0) \ge 0.95$ with lift $\ge 3.5 p_0$, or if temporal jump $\Delta_t X_{\cdot,j} = X_{t,j} - X_{t-1,j}$ satisfies $|\operatorname{Corr}(\Delta_t X_{\cdot,j}, r^{(m,k)})| \ge 0.58$.\\
\textbf{Stage 4 (Future-Cutoff Perturbation Invariance):} If $\operatorname{Build}(\cdot)$ is provided, for each $\tau_{\text{cut}} \in \mathcal{C}$ permute/scale raw records with $\tau \ge \tau_{\text{cut}}$, rebuild $\tilde{X}$, and flag \textbf{FAIL} if any row with $t_i - h < \tau_{\text{cut}}$ violates $|X_{i,j} - \tilde{X}_{i,j}| \le 10^{-6} + 10^{-5}|X_{i,j}|$.\\
\textbf{Output:} Per-column audit table; raise \texttt{TEPAuditError} if any column is flagged \textbf{FAIL}.\\
\bottomrule
\end{tabular}
\end{table}

Table~\ref{tab:tepaudit_summary} summarizes \textsc{TEP-Audit} results across all seven historical pipeline stages. Every pre-audit pipeline failed \textsc{TEP-Audit}, from $11/32$ ($34.4\%$) in \texttt{DualHead-GRU} and $35/127$ ($27.6\%$; $34/127$ prior to tightening Stage~2's threshold to $0.52$) in \texttt{AutoSearch-GBDT} to $26/150$ ($17.3\%$; $6/150$ in an intermediate snapshot) in \texttt{Hybrid-SSM-Stack} and $56/975$ ($5.7\%$) in \texttt{ST-Panel-Base}. Stage~4 cutoff-perturbation callbacks were executed on \texttt{AutoSearch-GBDT}, \texttt{Simplex-6-Ensemble}, and \texttt{Slope-Spec-GBDT} (catching multi-week hidden Markov and rolling-inflow boundary leaks across four ISO cutoffs), while Stages 1--3 audited all seven matrices. After lagging all operational/vessel features to $t-1$, setting \texttt{EV\_FUTURE=0}, substituting historical climatology, and removing target-week stock denominators, all remediated pipelines achieved $0$ failing columns.

\begin{table}[t]
\centering
\caption{\textbf{Programmatic TEP-Audit audit across seven historical pipeline stages ($h=1$).} Pre-audit fails count columns violating Stages 1--4; for \texttt{ST-Panel}, audited series include the rate-conversion denominator ($974+1=975$; $985+1=986$). Post-fix column counts reflect dropping un-laggable closeout peeks (\texttt{AutoSearch}, \texttt{Simplex-6}) or replacing inline formulas with lagged features (\texttt{Slope-Spec}).}
\label{tab:tepaudit_summary}
\small
\setlength{\tabcolsep}{2.5pt}
\begin{tabular*}{\textwidth}{@{\extracolsep{\fill}}llrrll@{}}
\toprule
\textbf{Pipeline} & \textbf{Paradigm} & \textbf{Pre $P$} & \textbf{Pre Fails} & \textbf{Primary Measurability \& Scoring Defects} & \textbf{Post} \\
\midrule
\texttt{ST-Panel-Base} & Panel XGB & 975 & $56$ ($5.7\%$) & 31 wk-$t$ wx + 24 \texttt{EV\_FUTURE} + $N_{s,t}$ denom & $0/975$ \\
\texttt{ST-Panel-GBDT} & Panel XGB & 986 & $25$ ($2.5\%$) & 24 \texttt{EV\_FUTURE=2} + $N_{s,t}$ + 5w mask & $0/986$ \\
\texttt{Hybrid-SSM-Stack} & 3-GBDT+EKF & 150 & $26$ ($17.3\%$) & Wk-$t$ vessel/tx/stock + holdout line + gates & $0/150$ \\
\texttt{AutoSearch-GBDT} & Etiology Stack & 127 & $35$ ($27.6\%$) & Wk-$t$ rx/bath/barge + \texttt{shift(-1..-3)} + line & $0/124$ \\
\texttt{Simplex-6-Ensemble} & 6-Way Simplex & 115 & $16$ ($13.9\%$) & Wk-$t$ rx/HMM + 250k simplex ($1.35\times$ wt) & $0/81$ \\
\texttt{Slope-Spec-GBDT} & Slope+MLP & 92 & $15$ ($16.3\%$) & Wk-$t$ rx/inflow + Lockbox line + all spikes & $0/95$ \\
\texttt{DualHead-GRU} & Seq.\ GRU & 32 & $11$ ($34.4\%$) & No-op \texttt{forecast} wx + $N_{s,t}$ + FA subset & $0/32$ \\
\bottomrule
\end{tabular*}
\end{table}

\subsection{Open-Source Validation on SynthFleet-72}
Because raw commercial production records are proprietary, we release the standalone \textsc{Temporal Event Predictor} suite (\texttt{tep\_audit.py} and \texttt{synthfleet\_benchmark.py} under \texttt{paper/code/}): a calibrated $72$-site, $340$-week ($18{,}426$ stocked site-week) synthetic coastal panel incorporating seasonal thermal regimes, $5\text{ km}$ and $20\text{ km}$ dispersal contagion, storm-skipped inspections ($5.34\times$ next-week onset lift), reactive crisis treatments, closeout harvest shrinkage, and toggleable Pathologies 1--7 (Table~\ref{tab:synthfleet}). On \textsc{SynthFleet-72}, \textsc{TEP-Audit} catches $6/6$ planted leaks ($100\%$ sensitivity, including a subtle $0.95 N_{s,t-1} + 0.05 N_{s,t}$ blend caught specifically by Stage~4) with $0/43$ false positives on clean features, while reproducing the collapse of leaky GBDT ($68.8\% \to 30.3\%$ at matched $5\%$ FPR), the gain of $W=16$ spatiotemporal panels over $W=1$ tabular features ($30.3\%$ vs.\ $20.2\%$), spatial permutation degradation ($-1.9\text{ pp}$), and neural recovery upon fixing zero-gradient \texttt{steps=1} ODE dynamics and $7\times$ holdout weather scaling ($1.8\% \to 27.5\%$ matched recall; WAPE $0.862 \to 0.815$).

\begin{table}[t]
\centering
\caption{\textbf{Reproducible open-benchmark validation on SynthFleet-72 (2026 holdout: $N=109$ onsets, $1{,}084$ calm weeks).} Standalone \textsc{TEP-Audit} flags $6/6$ planted leaks pre-fix and $0/43$ clean features post-fix.}
\label{tab:synthfleet}
\small
\setlength{\tabcolsep}{2.5pt}
\begin{tabular*}{\textwidth}{@{\extracolsep{\fill}}llrrrl@{}}
\toprule
\textbf{SynthFleet-72 Arm} & \textbf{Regime} & \textbf{$<26$ 5\% (FA\%)} & \textbf{@ 5\% FPR} & \textbf{pAUC} & \textbf{Diagnostic} \\
\midrule
Persist.\ (All Spikes) & Unmasked & $54.4\%$ ($130/239$) & n/a & n/a & Continuation mirage \\
Persist.\ (Onset-Masked) & Clean & $1.8\%$ ($4.80\%$) & $1.8\%$ ($2/109$) & $0.020$ & Sub-threshold baseline \\
Leaky GBDT (P1--P4) & $6/49$ leaks & $68.8\%$ ($5.07\%$) & $68.8\%$ ($75/109$) & $0.666$ & Flagged by \textsc{TEP-Audit} \\
\midrule
\texttt{Tabular-Floor} ($W{=}1$) & Clean ($0/9$) & $25.7\%$ ($5.54\%$) & $20.2\%$ ($22/109$) & $0.212$ & 1w lag baseline \\
\texttt{ST-Panel-GBDT} ($W{=}16$) & Clean ($0/43$) & \textbf{33.9\%} ($5.63\%$) & \textbf{30.3\%} (\textbf{33/109}) & \textbf{0.296} & $+10.1\text{ pp}$ vs.\ Floor \\
\hspace{0.4em}Zero-Imputed \texttt{NaN} & Clean & $31.2\%$ ($5.72\%$) & $26.6\%$ ($29/109$) & $0.276$ & $-3.7\text{ pp}$ vs.\ \texttt{NaN} \\
\hspace{0.4em}Scrambled Spatial & Clean & $28.4\%$ ($5.35\%$) & $28.4\%$ ($31/109$) & $0.294$ & $-1.9\text{ pp}$ spatial drop \\
\hspace{0.4em}Oracle Wk-$t$ SST & Oracle wx & $35.8\%$ ($5.63\%$) & $30.3\%$ ($33/109$) & $0.300$ & Clim.\ matches @ 5\% \\
\midrule
Seq.\ Net (Crippled P7) & P7 bugs & $14.7\%$ ($25.1\%$) & $1.8\%$ ($2/109$) & $0.032$ & $\nabla{=}0$, WAPE $.862$ \\
Seq.\ Net (Fixed RK2) & Repaired & $32.1\%$ ($6.64\%$) & $27.5\%$ ($30/109$) & $0.296$ & $\nabla{>}0$, WAPE $.815$ \\
\bottomrule
\end{tabular*}
\end{table}

\section{Clean Causal Rescoring Across Six Model Families}
\label{sec:rescore}

\subsection{Unified 40-Week Chronological Holdout Head-to-Head}
\begin{figure}[t]
  \centering
  \includegraphics[width=\textwidth]{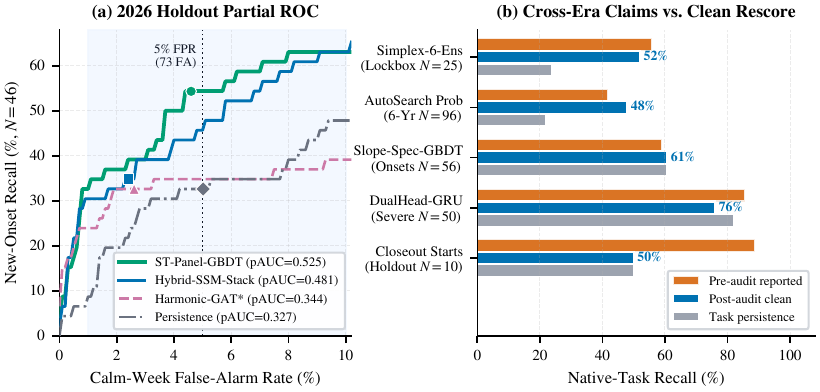}
  \caption{\textbf{Threshold-free partial ROC curves and cross-era causal rescoring.} \textbf{(a)} Unified 40-week 2026 holdout partial ROC curves ($N=46$ uncensored onsets, $1{,}455$ calm weeks; markers denote prior-year $<2026$ thresholds): \texttt{ST-Panel-GBDT} dominates across the entire $[1\%, 10\%]$ FPR band ($\operatorname{pAUC} = 0.525$). \textbf{(b)} Pre-audit reported recall vs.\ clean causal rescoring and task persistence across five native benchmarks.}
  \label{fig:rescore}
\end{figure}

To eliminate row-coverage discrepancies, future closeout peeking, ground-truth denominator artifacts, and false-alarm operating-point confounds simultaneously, Table~\ref{tab:unified_holdout} and Figure~\ref{fig:rescore}a evaluate all clean models on the \emph{exact common stocked 40-week holdout universe} (\texttt{2026/07..2026/46}: $1{,}661$ site-weeks where all models have finite causal predictions and $N_{s,t-1} \ge 8{,}000$; $1{,}455$ calm onset-eligible weeks; $N=46$ uncensored true new onsets under opening-stock rate $r^{\text{open}}_{s,t} \ge 0.10\%/\text{day}$; and $148$ total elevated weeks).

Three findings stand out:
\begin{enumerate}[leftmargin=18pt,itemsep=2pt,topsep=2pt]
  \item \textbf{Resolving the Operating-Point Confound on Hybrid Stacks:} Under strictly prior-year ($<2026$) thresholds, the 3-base-model \texttt{Hybrid-SSM-Stack} and single-model \texttt{Distilled-CatBoost} student fire conservatively in 2026 ($2.41\%\text{--}3.16\%$ realized FA, catching $16/46 = 34.8\%$), appearing barely above persistence's $15/46$ ($32.6\%$ at $5.02\%$ FA). Evaluating at \emph{alarm-matched} operating points reveals genuine ranking skill above persistence: at $2.5\%$ FPR ($36$ FAs), \texttt{Hybrid-SSM-Stack} catches $16/46$ ($34.8\%$) vs.\ persistence's $10/46$ ($21.7\%$), and at $5.0\%$ FPR ($73$ FAs) it rises to $21/46$ ($45.7\%$, $\operatorname{pAUC}_{[0.01,0.10]} = 0.481$; \texttt{Distilled-CatBoost} $20/46 = 43.5\%$). Meanwhile, the legacy 6-layer, 35+-model stack (\texttt{Legacy-6Layer-Stack}, never retrained cleanly) scored $15/43$ under holdout-tuned thresholds and $12/43$ under prior-year thresholds on the legacy closeout-censored mask.
  \item \textbf{Superiority of Spatiotemporal Panel GBDT:} De-leaked \texttt{ST-Panel-GBDT} ($20$-seed walk-forward ensemble, $0/986$ \textsc{TEP-Audit} fails) achieves the highest performance at \emph{every} operating point: $25/46$ ($54.3\%$) at its prior-year threshold ($4.60\%$ realized FA), $18/46$ ($39.1\%$) at matched $2.5\%$ FPR, $25/46$ ($54.3\%$) at matched $5.0\%$ FPR, and $\operatorname{pAUC}_{[0.01,0.10]} = 0.525$. Against persistence at matched $5.0\%$ FPR ($25/46$ vs.\ $15/46$, $13$ vs.\ $3$ discordant catches), exact two-sided McNemar $p = 0.0213$, with $95\%$ whole-site cluster bootstrap CI $[+2.0, +16.0]$ catches ($[+4.3, +36.2]\text{ pp}$) and $\Delta\operatorname{pAUC}$ CI $[+0.064, +0.322]$. (On the secondary $N=40$ subset excluding \texttt{set\_aside\_keys} closeouts, \texttt{ST-Panel-GBDT} leads persistence $22/40$ [$55.0\%$] vs.\ $14/40$ [$35.0\%$] at matched $5\%$ FPR, $\Delta\operatorname{pAUC}$ CI $[+0.057, +0.328]$; on the legacy $1{,}671$-row unadjusted denominator frame, it scores $20/43$ [$46.5\%$] censored and $25/53$ [$47.2\%$] uncensored vs.\ $11/43$ and $16/53$ for persistence.)
  \item \textbf{Pre-Fix Neural Checkpoint Under-Firing:} The 10-seed \texttt{Harmonic-GAT} entry in Table~\ref{tab:unified_holdout} evaluates the preserved pre-remediation neural checkpoints afflicted by Pathology~7 ($2.61\%$ realized FA, $\operatorname{pAUC} = 0.344$, $16/46 = 34.8\%$ at matched $5\%$ FPR), motivating the controlled neural bug-fix experiments in Section~\ref{sec:constructive}.
\end{enumerate}

\begin{table}[t]
\centering
\caption{\textbf{Unified 40-week chronological holdout rescoring (\texttt{2026/07..2026/46}, $1{,}661$ common stocked site-weeks, $1{,}455$ calm weeks, $N=46$ uncensored opening-stock onsets).} Reports prior-year ($<2026$) threshold recall, alarm-matched recall at exact $2.5\%$ ($36$ FA) and $5.0\%$ ($73$ FA) FPR, and $\operatorname{pAUC}_{[0.01,0.10]}$. $^{*}$Pre-fix Pathology-7 neural checkpoint.}
\label{tab:unified_holdout}
\small
\setlength{\tabcolsep}{1.8pt}
\begin{tabular*}{\textwidth}{@{\extracolsep{\fill}}llrrrrr@{}}
\toprule
\textbf{Model / Baseline} & \textbf{Status} & \textbf{$<26$ (FA\%)} & \textbf{@ 2.5\%} & \textbf{@ 5.0\%} & \textbf{pAUC} & \textbf{All ($148$)} \\
\midrule
Persist.\ ($\ge 0.10\%/\text{d}$) & Exact rule & $0/46$ ($0.00\%$) & n/a & n/a & n/a & $102/148$ ($68.9\%$) \\
Persist.\ ($<26$ $5\%$ line) & Clean & $15/46$ ($5.02\%$) & $10/46$ ($21.7\%$) & $15/46$ ($32.6\%$) & $0.327$ & $117/148$ ($79.1\%$) \\
\midrule
\texttt{Hybrid-SSM-Stack} & Holdout-5\% & $23/46$ ($4.05\%$) & $18/46$ ($39.1\%$) & $23/46$ ($50.0\%$) & $0.476$ & $105/148$ ($70.9\%$) \\
\texttt{Hybrid-SSM-Stack} & Clean & $16/46$ ($2.41\%$) & $16/46$ ($34.8\%$) & $21/46$ ($45.7\%$) & $0.481$ & $95/148$ ($64.2\%$) \\
\texttt{WaveGate-Stack} & Clean & $16/46$ ($2.82\%$) & $15/46$ ($32.6\%$) & $21/46$ ($45.7\%$) & $0.460$ & $97/148$ ($65.5\%$) \\
\texttt{DualRegime-Stack} & Clean & $17/46$ ($3.02\%$) & $16/46$ ($34.8\%$) & $19/46$ ($41.3\%$) & $0.450$ & $98/148$ ($66.2\%$) \\
\texttt{Surprisal-GBDT} & Clean & $17/46$ ($3.02\%$) & $16/46$ ($34.8\%$) & $17/46$ ($37.0\%$) & $0.444$ & $102/148$ ($68.9\%$) \\
\texttt{Distilled-CatBoost} & Clean & $16/46$ ($3.16\%$) & $14/46$ ($30.4\%$) & $20/46$ ($43.5\%$) & $0.450$ & $100/148$ ($67.6\%$) \\
\texttt{Harmonic-GAT}$^{*}$ & P7 ckpt & $15/46$ ($2.61\%$) & $15/46$ ($32.6\%$) & $16/46$ ($34.8\%$) & $0.344$ & $99/148$ ($66.9\%$) \\
\midrule
\textbf{\texttt{ST-Panel-GBDT}} & \textbf{Clean} & \textbf{25/46} (\textbf{4.60\%}) & \textbf{18/46} (\textbf{39.1\%}) & \textbf{25/46} (\textbf{54.3\%}) & \textbf{0.525} & \textbf{126/148} (\textbf{85.1\%}) \\
\bottomrule
\end{tabular*}
\end{table}

\subsection{Cross-Era Native Benchmark Rescoring}
Table~\ref{tab:cross_era} and Figure~\ref{fig:rescore}b audit each historical model family on its native task definition:
\begin{itemize}[leftmargin=16pt,itemsep=2pt,topsep=2pt]
  \item \textbf{Quiet-to-Severe Jumps ($\ge 2.0\%/\text{week}$):} Across 2021--2026 ($N=96$), \texttt{Simplex-6-Ensemble} shifts from $55/96$ ($592$ FA) to $52/96$ ($504$ FA; $52/96$ at matched $5\%$ FPR, $\operatorname{pAUC}=0.529$), while single-family \texttt{AutoSearch-GBDT} (\texttt{prob}) \emph{improves} from $40/96$ ($592$ FA) to $46/96$ ($594$ FA; $44/96$ at matched $5\%$ FPR) once noisy unlagged reactive features are removed. Notably, for \texttt{AutoSearch-GBDT}'s quantile head (\texttt{P85}), omitting 2020 out-of-fold reference scores leaves year 2021 uncalibrated (\texttt{thr=null}, $0/31$ catches), creating an apparent $41/96 \to 28/96$ drop; supplying 5-fold site-grouped 2020 OOF scores restores clean recall to $41/96$ ($42.7\%$, and $28/65 = 43.1\%$ on 2022--2026). On the unseen 2025--2026 Lockbox ($N=25$) at matched $5.0\%$ FPR ($182$ FAs), \texttt{Simplex-6-Ensemble} catches $13/25$ (\texttt{prob}, $\operatorname{pAUC}=0.570$) and $14/25$ (\texttt{P85}, $\operatorname{pAUC}=0.554$) vs.\ \texttt{AutoSearch-GBDT}'s $12/25$ (\texttt{prob}, $13/25$ at prior-year line) and $13/25$ (\texttt{P85}), with exact McNemar $p = 0.625$: $>250{,}000$-point simplex search added no statistically significant Lockbox catch gain, though both beat onset persistence ($6/25$, $\operatorname{pAUC}=0.253$) by $>2\times$.
  \item \textbf{Slope Specialists and Sequence GRU:} Clean \texttt{Slope-Spec-GBDT} matches persistence identically on Lockbox new onsets ($34/56$ vs.\ $34/56$) and trails slightly on all elevated weeks ($94/122$ vs.\ $97/122$). Across full 2026 severe weeks ($\ge 0.50\%/\text{day}$, $N=50$), \texttt{DualHead-GRU} with causal forecast weather catches $38/50$ ($109$ FA) native and $39/50$ ($140$ FA) at prior-year $5\%$ FA, trailing persistence ($41/50$ at $80$ FA; $42/50$ at $93$ FA).
\end{itemize}

\begin{table}[t]
\centering
\caption{\textbf{Cross-era pre-audit vs.\ clean causal rescoring on each pipeline's native benchmark.} Includes matched-$5\%$-FPR Lockbox diagnostics and 2020 OOF cold-start correction ($^{\dagger}$2022--26 subset: $28/65$).}
\label{tab:cross_era}
\small
\setlength{\tabcolsep}{2.4pt}
\begin{tabular*}{\textwidth}{@{\extracolsep{\fill}}lrrrr@{}}
\toprule
\textbf{Pipeline \& Native Task} & \textbf{Caught (Pre)} & \textbf{Caught (Clean)} & \textbf{FAs (Pre / Cln)} & \textbf{@ 5\% (pAUC)} \\
\midrule
\texttt{Simplex-6} (21--26 $\ge 2\%/\text{wk}$) & $55/96$ ($57.3\%$) & $52/96$ ($54.2\%$) & $592$ / $504$ & $52/96$ ($0.529$) \\
\texttt{AutoSearch prob} (21--26 $\ge 2\%/\text{wk}$) & $40/96$ ($41.7\%$) & $46/96$ ($47.9\%$) & $592$ / $594$ & $44/96$ ($0.457$) \\
\texttt{AutoSearch P85} (w/ 2020 OOF)$^{\dagger}$ & $41/96$ ($42.7\%$) & $41/96$ ($42.7\%$) & $592$ / $608$ & $41/96$ ($0.428$) \\
\hspace{0.4em}Persistence 21--26 (new / all) & $19/96$ ; $255/357$ & $21/96$ ; $261/363$ & $592$ / $619$ & $20/96$ ($0.239$) \\
\midrule
\texttt{Simplex-6} (Lockbox, P85 / prob) & $14/25$ ($56.0\%$) & $13/25$ ($52.0\%$) & $182$ / $93$ & $14/25$ ($0.554$) \\
\texttt{AutoSearch} (Lockbox, prob / P85) & $13/25$ ($52.0\%$) & $13/25$ ($52.0\%$) & $182$ / $194$ & $12/25$ ($0.495$) \\
\hspace{0.4em}Persistence Lockbox (new / all) & $6/25$ ; $94/120$ & $6/25$ ; $97/122$ & $182$ / $240$ & $6/25$ ($0.253$) \\
\midrule
\texttt{Slope-Spec} (Lockbox all / new) & $96/120$ ; $33/56$ & $94/122$ ; $34/56$ & $198/230$ ; $152/222$ & Parity w/ Pers. \\
\hspace{0.4em}Persistence Lockbox (all / new) & $94/120$ ; $31/56$ & $97/122$ ; $34/56$ & $198/252$ ; $196/273$ & n/a \\
\midrule
\texttt{DualHead-GRU} (2026 $\ge .5\%/\text{d}$) & $18/21$ ($85.7\%$) & $38/50$ ; $39/50$ & $12$ / $109$ ; $140$ & Trails Pers. \\
\hspace{0.4em}Persistence 2026 (all / new) & $41/50$ ; $0/9$ & $42/50$ ; $2/9$ & $80/93$ ; $0/90$ & n/a \\
\midrule
Closeout Starts (\texttt{set\_aside}) & $8/9$ ($88.9\%$) & $5/10$ ($50.0\%$) & $0$ / $0$ & $N_t \to N_{t-1}$ \\
\bottomrule
\end{tabular*}
\end{table}

\section{Constructive Spatiotemporal Mechanisms and Falsification Controls}
\label{sec:constructive}

\paragraph{Explicit Regime Disclosure and Zero-Leak Verification.}
Because historical ablations in Rounds 3--14 and the Nov 22 deep-review suite were executed sequentially as leaks were discovered, we distinguish three experimental regimes in Table~\ref{tab:dead_ends} and Figure~\ref{fig:ablation}: (i) \emph{Regime H1}: pre-climatology paired walk-forward runs sharing realized week-$t$ floor weather (\texttt{R3--R13} with $N=301$ or $271$, plus pre-climatology \texttt{R13 B1} / \texttt{R14 E} with $N=279$ pick, $N=39$ holdout); (ii) \emph{Regime H2}: climatology-weather paired runs (\texttt{R14 clim} / \texttt{DeepReview}, $N=279$ pick, $N=39$ holdout) where baseline and treatment arms shared identical \texttt{EV\_FUTURE=2} and $N_{s,t}$ conventions; and (iii) \emph{Regime Z (Strict Zero-Leak Verification)}: a fresh $10$-seed paired walk-forward suite ($2022\text{--}2026$, $N=348$ uncensored opening-stock onsets, \path{paper/verify_zero_leak_ablations.py}) enforcing $0/986$ \textsc{TEP-Audit} failures, \texttt{EV\_FUTURE=0}, climatology weather, $N_{s,t-1}$ eligibility, and prior-year $5\%$ thresholds. Crucially, every constructive claim below holds in \emph{both} historical paired contrasts and strict Regime~Z verification.

\subsection{Spatiotemporal Lag-Climatology Flattening and the Window-Horizon Law}
Replacing flat 1-week \texttt{Tabular-Floor} features with the flattened $41 \times 22$ site-history panel (\texttt{ST-Panel-Base}: $41$ mortality, cause-mix, census, feed, oxygen, treatment, weather/SST, and tidal series across $W=16$ lags $a-15\dots a$ plus $6$ forward astronomical/1991--2020 climatology slots, alongside $72$ year-free floor and $5$ background excess/CUSUM \texttt{BKD} features) yielded $+15.7$ catches in Regime~H1 ($95\%$ CI $[+6.6, +25.3]$) and $+12.0$ prior-$5\%$ catches ($95\%$ CI $[-1.0, +26.0]$) with $\Delta\operatorname{pAUC}_{[0.01,0.10]} = +0.0264$ ($95\%$ site-cluster CI $[+0.0008, +0.0529]$) in strict zero-leak Regime~Z ($124 \to 136/348$). Conversely, applying a 2D CNN directly to the unflattened $41 \times 22$ grid lost $-14.6$ catches, reflecting heterogeneous row semantics and axis-aligned threshold structure \cite{grinsztajn2022why}.

\begin{figure}[t]
  \centering
  \includegraphics[width=\textwidth]{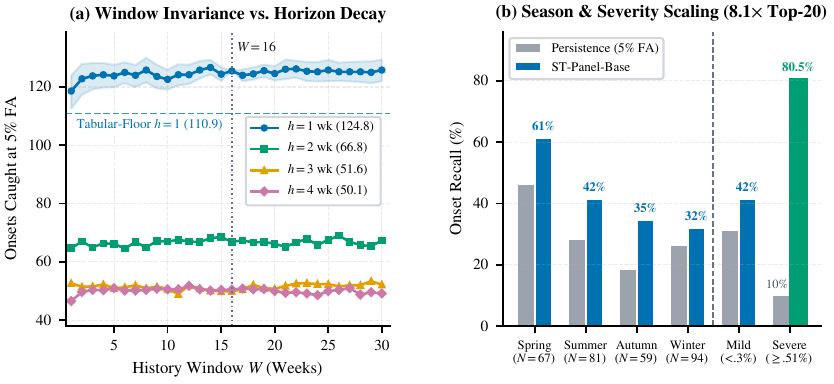}
  \caption{\textbf{Window-horizon predictability surface and severity scaling.} \textbf{(a)} Onset catches across $W \in \{1,\dots,30\}$ weeks and $h \in \{1,\dots,4\}$ ($120$ panel arms $+$ $8$ anchors, $20$ seeds/arm; ribbon shows paired $95\%$ site-cluster CI relative to $W=16$ at $h=1$). \textbf{(b)} Seasonal ($2022\text{--}2025$, $10$-seed) and severity ($2022\text{--}2026$, $20$-seed) recall vs.\ alarm-matched persistence ($80.5\%$ vs.\ $10.0\%$ on top-20 $\ge 0.51\%/\text{day}$ catastrophes).}
  \label{fig:sweep}
\end{figure}

Across a uniform $128$-arm grid ($120$ spatiotemporal panel arms $W \in \{1,\dots,30\} \times h \in \{1,2,3,4\}$ plus $8$ floor/death-history anchors, $20$ seeds/arm $= 2{,}560$ fits in Regime~H1; Figure~\ref{fig:sweep}a), \textbf{history window length is invariant for $W \in [3, 30]$ weeks} (only $W=1$ degrades significantly: $-6.9$, $95\%$ CI $[-12.9, -1.5]$ at $h=1$ and $-3.9$, $[-7.4, -0.5]$ at $h=4$, whereas across $W \ge 2$ only $2/112$ comparisons vs.\ $W=16$ clear zero at $\alpha=0.05$, below nominal chance), whereas \textbf{lead time governs predictability}, dropping $2.5\times$ from $125.5$ catches at $h=1$ to $66.9$ ($h=2$), $50.0$ ($h=3$), and $50.5$ ($h=4$). Stratifying $h=1$ recall by season ($10$-seed mean, $2022\text{--}2025$) and outbreak size ($20$-seed mean, $2022\text{--}2026$; Figure~\ref{fig:sweep}b) shows that \texttt{ST-Panel-Base} catches $\mathbf{16.1/20}$ ($\mathbf{80.5\%}$) of top-20 catastrophic outbreaks ($\ge 0.51\%/\text{day}$) versus $\mathbf{2/20}$ ($\mathbf{10.0\%}$) for alarm-matched persistence ($\mathbf{8.1\times}$ lift), compared to $41.6\%$ ($126.1/303$) vs.\ $31.4\%$ ($95/303$) on mild outbreaks ($<0.30\%/\text{day}$).

\subsection{Informative Missingness (\texttt{B1}), Skipped-Dive Aliasing, and Tree Symmetry}
Imputing standardized panel entries to $0.0$ conflates ``cage uninspected or sensor absent'' with ``mean physical reading'' \cite{rubin1976inference,josse2024consistency}. Preserving native \texttt{NaN} routing (\texttt{B1}) improved rolling ranking ($\Delta\operatorname{bpAUC}_{12\text{w}} = +0.008$, $95\%$ CI $[+0.003, +0.014]$ in Regime~H1) and added $\mathbf{+5.0}$ prior-$5\%$ catches ($\mathbf{95\%\text{ CI }[+1.0, +9.0]}$, $131 \to 136/348$) in strict zero-leak Regime~Z.

Physical telemetry audits explain why missingness and exact zeros carry acute hazard signal (Figure~\ref{fig:crippling}a): stocked weeks reporting \emph{exact zero} deaths ($n=1{,}078$) exhibit a $\mathbf{9.46\%}$ next-week onset rate versus $\mathbf{3.06\%}$ on non-zero calm weeks ($\mathbf{3.09\times}$ lift), rising to $\mathbf{10.20\%}$ ($n=598$) when zero-death reports coincide with gale-force winds ($3.33\times$ vs.\ non-zero calm weeks; $3.11\times$ vs.\ all other weeks at $3.28\%$). Storm-week zeros and missing oxygen profiles reflect \emph{skipped diver collections}, shifting accumulated carcasses into week $t$. Consequently, replacing depth-wise \texttt{XGBoost} \cite{chen2016xgboost,twala2008good} with symmetric oblivious trees (\texttt{CatBoost} \cite{prokhorenkova2018catboost}) on the identical native-\texttt{NaN} matrix lost $\mathbf{-19.0}$ catches ($95\%$ CI $[-34.0, -6.0]$, $\Delta\operatorname{bpAUC}_{12\text{w}} = -0.0585$ in Regime~H2) because oblivious trees enforce a single global split condition and \texttt{NaN} direction across an entire level, whereas leaf-wise \texttt{LightGBM} \cite{ke2017lightgbm} closely matched \texttt{XGBoost} ($-3.0$ standalone; $+2.0$ when blended $60/40$).

\subsection{Spatial Neighbor Contagion (\texttt{F14}) and Falsification Controls}
Feature block \texttt{F14} captures waterborne pathogen drift and bay-scale hydrographic shocks via six strictly lagged ($a = t-1$ and $a-1 = t-2$, self-site excluded) features normalized strictly over finite stocked neighbor observations $\mathbb{I}[\text{finite}(v_{s',\tau})]$:
\begin{equation}
  P^{(\ell)}_{s,\tau}(v) = \frac{\sum_{s' \neq s} \exp\bigl(-d_{\text{GPS}}(s,s')/\ell\bigr)\,\mathbb{I}[\text{finite}(v_{s',\tau})]\,v_{s',\tau}}{\sum_{s' \neq s} \exp\bigl(-d_{\text{GPS}}(s,s')/\ell\bigr)\,\mathbb{I}[\text{finite}(v_{s',\tau})]}, \qquad \ell \in \{5\text{ km}, 20\text{ km}\},
  \label{eq:f14}
\end{equation}
comprising 1-week rate $P^{(\ell)}_{s,a}(r)$ and 2-week cumulative rate $P^{(\ell)}_{s,a}(r) + P^{(\ell)}_{s,a-1}(r)$ for $\ell \in \{5, 20\}\text{ km}$, $20\text{ km}$ lagged neighbor treatment rate $P^{(20)}_{s,a}(\text{tx})$, and leave-one-out same-Bay-Management-Area mean rate.

\begin{figure}[t]
  \centering
  \includegraphics[width=\textwidth]{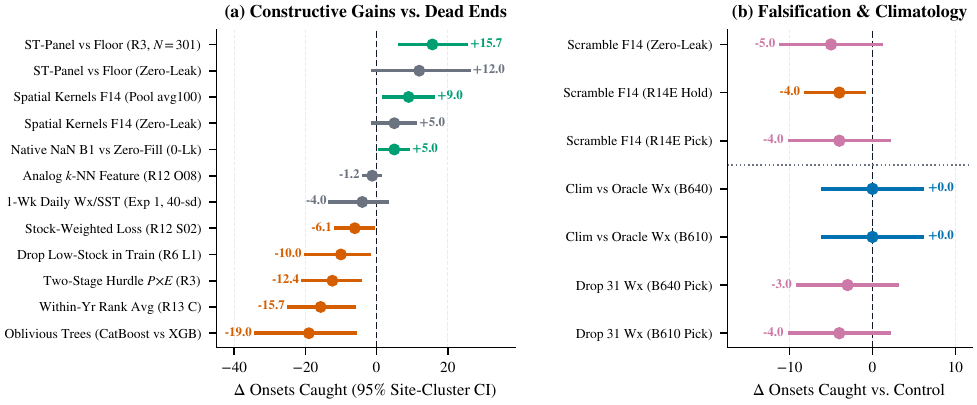}
  \caption{\textbf{Paired cluster-bootstrap ablations and Cleveland dot-and-CI falsification controls.} \textbf{(a)} Whole-site $95\%$ bootstrap intervals across constructive gains (both historical and strict zero-leak Regime~Z) versus confirmed dead ends. \textbf{(b)} Falsification controls centered at zero: within-week spatial permutation of \texttt{F14} degrades catches and ranking, whereas 1991--2019 climatology matches oracle week-$t$ weather.}
  \label{fig:ablation}
\end{figure}

In Regime~H2, individual $20$-seed climatology batches showed substantial finite-seed variance ($+11$, $+6$, $+5$, $+7$, and $+8$ pick catches across batches $610\text{--}739$; only $1/3$ initial batches cleared zero alone before sequential expansion to $5$ batches), motivating pooled $100$-seed inference ($+9.0$ pick catches, $106 \to 115/279$, whole-site $95\%$ CI $[+2.0, +16.0]$, two-way CGM $95\%$ CIs $[+0.7, +17.3]$ on $16$-week blocks [$t_{13}$] and $[-0.8, +18.8]$ on $12$-week blocks [$t_{18}$], $\Delta\operatorname{bpAUC}_{16\text{w}} = +0.010$ $[+0.001, +0.020]$) and independent verification in strict zero-leak Regime~Z, where adding \texttt{F14} lifts catches from $136 \to 141/348$ ($95\%$ CI $[-1.0, +11.0]$; $+6$ at matched $5\%$ FA) with $\Delta\operatorname{pAUC}_{[0.01,0.10]} = +0.0091$ ($95\%$ site-cluster CI $[+0.0004, +0.0166]$). Two falsification controls confirm physical mechanism (Figure~\ref{fig:ablation}b):
\begin{enumerate}[leftmargin=18pt,itemsep=2pt,topsep=2pt]
  \item \textbf{Within-Week Spatial Permutation:} Permuting the six \texttt{F14} columns across sites within each calendar week preserves exact fleet-wide seasonal timing while breaking geographic adjacency. In Regime~H1 (\texttt{R14 E}), permutation reduced holdout catches by $-4.0$ ($21 \to 17/39$, $95\%$ CI $[-8.0, -1.0]$) and pick catches by $-4.0$ ($112 \to 108$, $95\%$ CI $[-10.0, +2.0]$). Repeating this exact control in strict zero-leak Regime~Z ($0/986$ fails) erases the entire \texttt{F14} gain ($141 \to 136/348$ at identical $416$ FAs; $154 \to 146 = -8$ at matched $5\%$ FA) and reduces $\operatorname{pAUC}_{[0.01,0.10]}$ by $\mathbf{-0.0118}$ ($\mathbf{95\%\text{ CI }[-0.0192, -0.0050]}$).
  \item \textbf{Climatology Sufficiency (\texttt{R14 A}):} Replacing all $31$ oracle week-$t$ floor weather/SST columns with 1991--2019 day-of-year normals shifted \texttt{ST-Panel-GBDT} pick catches by $0, 0, -5, +1$ (mean $-1.0$) and holdout catches by $-2\text{ to }+2$ (mean $-0.25$) across four $20$-seed batches ($116 \to 116$ pick on batch $610$; $114 \to 114$ on batch $640$), whereas \emph{dropping} those $31$ columns cost $-4.0$ (batch $610$) and $-3.0$ (batch $640$) pick catches. Seasonal regime context, rather than 7-day synoptic weather skill, drives 1-week interaction splits, mirroring static-versus-dynamic decompositions in spatiotemporal learning \cite{kowal2025static}.
\end{enumerate}

\subsection{Reversing Silent Neural Starvation}
\begin{figure}[t]
  \centering
  \includegraphics[width=\textwidth]{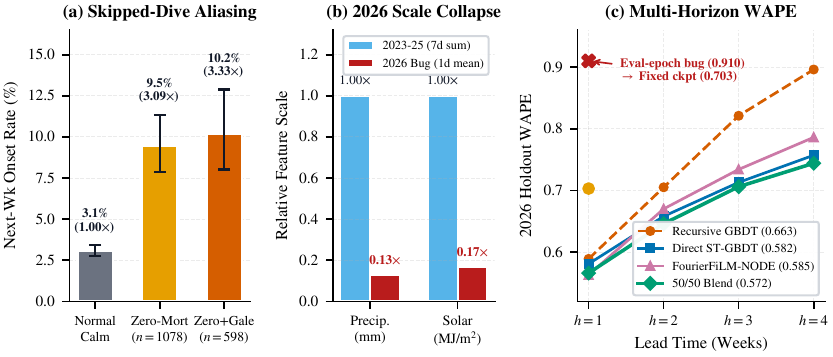}
  \caption{\textbf{Operational data aliasing, holdout scale collapse, and neural WAPE recovery.} \textbf{(a)} Next-week onset rate ($95\%$ Wilson CIs) showing $3.09\times$ ($3.33\times$ in gales) lift after zero-death weeks due to skipped dives. \textbf{(b)} Unfixed daily-mean aggregation in 2026 collapsed precipitation ($0.13\times$) and solar ($0.17\times$) scales relative to 2023--2025 weekly sums. \textbf{(c)} Fixing curriculum/ODE/masking bugs cuts $h=1$ WAPE ($0.910 \to 0.563$) and yields a $50/50$ GBDT + \texttt{FourierFiLM-NODE} blend beating recursive rollout by $13.6\%$ over 4 weeks.}
  \label{fig:crippling}
\end{figure}

Repairing all seven neural pipeline defects in Pathology~7 within a compact $296\text{k}$-parameter architecture (\texttt{FourierFiLM-NODE}: $L=22$ sequence recurrence, $14.765$-day spring-neap harmonics + FiLM conditioning \cite{perez2018film}, active $4$-step RK2 Neural ODE \cite{chen2018neuralode} with learned gate $g_{\text{phys}} = 0.489 \pm 0.004$, stocked-only loss masking, winsorized $[-6,6]$ scaling, and uniform weekly weather sums, evaluated in Regime~H2) lifted 1-week pick catches by $+6.0$ ($91.0 \to 97.0$) over a non-rhythmic sequence net and $+4.0$ ($\Delta\operatorname{bpAUC}_{12\text{w}} = +0.014$) over a 112-day daily 1D-CNN. While standalone neural models still trail \texttt{ST-Panel-GBDT} in the extreme $5\%$ onset tail ($97$ vs.\ $115/279$), bug-fixed \texttt{FourierFiLM-NODE} beats Direct \texttt{ST-Panel-GBDT} on continuous $h=1$ holdout mortality volume error (WAPE $\mathbf{0.563}$ vs.\ $0.581$), and a $50/50$ blend achieves the lowest error at $h \in \{2,3,4\}$, cutting 4-week cumulative holdout WAPE to $\mathbf{0.572}$ ($\mathbf{-13.6\%}$ vs.\ recursive GBDT rollout $0.663$, $-41.4\%$ vs.\ persistence $0.977$; Figure~\ref{fig:crippling}c).

\begin{table}[t]
\centering
\caption{\textbf{Constructive mechanisms vs.\ verified dead ends, with explicit evaluation regime and sample size.} Regime~Z denotes strict zero-leak verification ($0/986$ \textsc{TEP-Audit} fails, uncensored $r^{\text{open}}_{s,t}$, $N=348$). For pooled \texttt{F14} (\texttt{avg100}), two-way CGM $95\%$ CI is $[+0.7, +17.3]$ ($16\text{w}$, $t_{13}$) and $[-0.8, +18.8]$ ($12\text{w}$, $t_{18}$).}
\label{tab:dead_ends}
\small
\setlength{\tabcolsep}{1.9pt}
\begin{tabular*}{\textwidth}{@{\extracolsep{\fill}}llrrl@{}}
\toprule
\textbf{Hypothesis} & \textbf{Regime ($N$)} & \textbf{$\Delta$Catches ($95\%$ CI)} & \textbf{$\Delta$pAUC ($95\%$ CI)} & \textbf{Mechanism} \\
\midrule
\texttt{ST-Panel} vs.\ \texttt{Floor} & Z($348$)/H1($301$) & $+12[-1,26]$ / $+15.7[6.6,25.3]$ & $+.026$ $[+.001,+.053]$ & 16w lags + clim. \\
\texttt{F14} ($5,20\text{ km}$) & Z($348$)/H2($279$) & $+5[-1,11]$ / $+9.0[2.0,16.0]$ & $+.009$ $[+.0004,+.017]$ & Local contagion \\
Native \texttt{NaN} (\texttt{B1}) & Z($348$)/H1($279$) & $+5[+1,+9]$ / $-1.0$ & $+.008$ (12w bpAUC H1) & Skipped dives $\neq 0$ \\
Scrambled \texttt{F14} & Z($348$)/H1($39$) & $-5[-11,1]$ / $-4[-8,-1]$ & $-.012$ $[-.019,-.005]$ & GPS adjacency test \\
\midrule
Analog $k$-NN (\texttt{O08}) & H1 ($271$) & $-1.2$ $[-3.7, +1.1]$ & $-.002$ (global) & 73-wx dilution \\
Daily Wx/SST (\texttt{1A}) & H2 ($279$) & $-4.0$ $[-13.0, +3.0]$ & $-.004$ (16w bpAUC) & 2--4w incubation \\
Stock Weight (\texttt{S02}) & H1 ($271$) & $-6.1$ $[-11.5, -1.0]$ & $-.015$ (global) & Megasite splits \\
Drop Low-Stock (\texttt{L1}) & H1 ($301$) & $-10.0$ $[-20.0, -2.0]$ & $-.020$ (global) & Starves closeouts \\
Hurdle ($P {\times} \mathbb{E}$) & H1 ($301$) & $-12.4$ $[-20.7, -4.6]$ & $-.024$ (global) & Noisy 1w tail \\
Within-Yr Rank & H1 ($271$) & $-15.7$ $[-24.7, -6.3]$ & $-.030$ ($-.041$ ho) & Erases yr level \\
Oblivious (\texttt{CatBoost}) & H2 ($279$) & $-19.0$ $[-34.0, -6.0]$ & $-.054$ (16w bpAUC) & Global \texttt{NaN} split \\
\bottomrule
\end{tabular*}
\end{table}

\section{Discussion, Verification Checklist, and Limitations}
\label{sec:discussion}

\paragraph{Seven Enforceable Invariants for Operational Early-Warning Benchmarks.}
For practitioners and automated ML loops deploying rare-event forecasters on relational panels, we distill seven mechanical checks:
(1) \emph{Opening-stock vs.\ decision-stock separation}: define ground-truth rates on $N^{\text{open}}_{s,t} = \max(N_{s,t-1}, N_{s,t}+d_{s,t})$ while converting predictions and filtering eligibility strictly on $N_{s,t-h}$;
(2) \emph{Booking-timestamp provenance}: forbid period-$t$ interventions unless backed by immutable $\tau_{\text{book}} \le t-h$;
(3) \emph{Four-stage TEP-Audit gates}: run offset, deseasonalized anomaly, sparse shock, and raw-table cutoff-perturbation checks on the final concatenated design matrix;
(4) \emph{Onset masking with dual persistence}: evaluate $\mathcal{E}_h$ alongside both all-spike and onset-masked persistence;
(5) \emph{Prior-period calibration + matched-FPR/pAUC reporting}: set $\hat{q}_{1-\alpha}$ strictly on $\operatorname{year}(u) < \text{yr}$ and report alarm-matched recall and $\operatorname{pAUC}_{[0.01,0.10]}$ to eliminate threshold-conservatism confounds;
(6) \emph{$hv$-block embargoes and cluster-count-aware inference}: embargo rolling blocks by $(W_{\text{fut}}, W_{\text{past}})$ and pair site-cluster bootstrap with two-way CGM when $G_{\text{block}}$ is sufficiently large ($\ge 14$); and
(7) \emph{Step-0 gradient and holdout scale probes}: assert $\|\nabla_{\theta_{\text{sub}}} \mathcal{L}\| > 0$ on every physics/ODE branch at initialization and verify holdout aggregation parity before claiming tree superiority over deep learning.

\paragraph{Limitations.}
First, statistical power on single-year rare onsets ($N=46$ in the 40-week holdout; $G_{\text{block}}=4$) is bounded: while \texttt{ST-Panel-GBDT} beats persistence ($p=0.021$), its $+4$ catch edge over clean \texttt{Hybrid-SSM-Stack} at matched $5\%$ FPR ($25/46$ vs.\ $21/46$, $p=0.289$) has wide confidence intervals ($[-2, +10]$), and $>50$ hypotheses were explored across fourteen rounds (though applying Benjamini-Hochberg FDR across the seven Round~13 candidate blocks \texttt{F9..F15} plus \texttt{B1} underscores why independent zero-leak confirmation and spatial-scramble falsification were essential). Second, observational early-warning models cannot answer counterfactual scheduling queries (``should we run thermal delousing next Thursday under low oxygen?''): naive feature toggling in \texttt{ST-Panel-GBDT} predicts $+0.0002\%$ mortality versus $+0.61\%$ doubly robust ATT \cite{robins1994estimation,chernozhukov2018dml} because predictive targets exclude acute treatment-coded losses and treatments are confounded by health status \cite{overton2019delousing}. Third, across $318$ historical outbreaks, $54.4\%$ ($173/318$) were missed by $\ge 8/10$ seeds: $15.6\%$ ($27/173$) exhibited zero prior weekly precursor flags, while the remaining $84.4\%$ ($146/173$) carried only generic weekly flags already present in $74.3\%$ of ordinary calm weeks, indicating that breaking the $\sim 55\%$ 1-week ceiling requires continuous in-cage oxygen/temperature loggers and explicit diver-skip records \cite{oliveira2021salmon}.

\section{Conclusion}
\label{sec:conclusion}

Chronological train-test splitting is necessary but far from sufficient for trustworthy operational early warning. Auditing six machine learning paradigms across $23{,}589$ commercial marine site-weeks and the open \textsc{SynthFleet-72} benchmark demonstrated how subtle filtration violations inflate complex ensembles while silent implementation bugs starve neural baselines. Enforcing programmatic \textsc{TEP-Audit} verification and matched-operating-point causal rescoring eliminates mirage alarms and isolates durable predictive structure: $16$-week spatiotemporal lag-climatology panels, native missingness routing over storm-skipped inspections, and $5\text{--}20\text{ km}$ exponential neighbor contagion.

\appendix
\section{Model Taxonomy, Repository Provenance, and Hyperparameters}
\label{app:repro}

Table~\ref{tab:repo_map} maps canonical paper model names to internal repository scripts, architectural specifications, and training hyperparameters for full audit traceability.

\begin{table}[h]
\centering
\caption{\textbf{Mapping between canonical manuscript names, repository artifacts, and key hyperparameters.}}
\label{tab:repo_map}
\small
\setlength{\tabcolsep}{2.2pt}
\begin{tabular*}{\textwidth}{@{\extracolsep{\fill}}lll@{}}
\toprule
\textbf{Canonical Name} & \textbf{Internal ID \& Script} & \textbf{Architecture \& Hyperparameters} \\
\midrule
\texttt{Tabular-Floor} & \texttt{Floor} (\texttt{lib.py}) & XGB $d^{1/3}$ reg., $72\text{--}77$ cols, depth $5$, lr $.03$ \\
\texttt{ST-Panel-Base} & \texttt{Picture16+Floor} (\texttt{picture.py}) & $41{\times}22$ ($902$)+Floor ($72$)+BKD ($5$), \texttt{EV=0} \\
\texttt{ST-Panel-GBDT} & \texttt{R14 B1+F14} (\texttt{rescore\_all\_5*.py}) & $985$ cols ($+1$ denom $=986$), $20$/$100$ seeds \\
\texttt{Hybrid-SSM-Stack} & \texttt{Goose I06} (\texttt{rescore\_goose*.py}) & 3 GBDTs $+$ GPU EKF SSM ($150$ cols) \\
\texttt{WaveGate/DualReg} & \texttt{Goose I04/I03/I10} (\texttt{run\_gen2*.py}) & 3 GBDTs w/ wave-gate / regime / surprisal \\
\texttt{Distilled-CatBoost} & \texttt{Goose W02} (\texttt{ways\_tree*.py}) & Multi-horizon CatBoost student on OOF \\
\texttt{Legacy-6Layer-Stack} & \texttt{REF\_Goose\_6Layer} (\texttt{slope*.pkl}) & Pre-audit 6-layer, 35+-model stack \\
\texttt{Simplex-6-Ensemble} & \texttt{Arena SixWay} (\texttt{step1\_train*.py}) & 6 LGBM specialists ($150$ trees, wt $1.35$) \\
\texttt{AutoSearch-GBDT} & \texttt{KarpathyChamp} (\texttt{wire\_sec7*.py}) & 20-seed LGBM/CatBoost etiology stack \\
\texttt{Slope-Spec-GBDT} & \texttt{Hydro-Bio M8} (\texttt{step5\_retrain*.py}) & 7 GBDTs $+$ Joint4Vec MLP (Huber $\delta{=}.85$) \\
\texttt{DualHead-GRU} & \texttt{spike\_poc} (\texttt{spike\_poc/train.py}) & 1-layer GRU ($W{=}4$, $32$ cols, $90$ ep) \\
\texttt{Harmonic-GAT} & \texttt{Subtle\_Music} (\texttt{Subtle\_Music.py}) & 10-seed GAT$+$GRU$+$ODE ckpt ($3.38\text{M}$) \\
\texttt{Curr-Harmonic-GAT} & \texttt{Steel\_Guitar} (\texttt{steel\_guitar*.py}) & 3-stage GRU$\to$GAT$\to$ODE (ep $2\text{--}5$) \\
\texttt{FourierFiLM-NODE} & \texttt{N1\_MusicManV2} (\texttt{exp3\_music*.py}) & $296\text{k}$ params, $L{=}22$, Fourier$+$FiLM, RK2 \\
\bottomrule
\end{tabular*}
\end{table}

\bibliographystyle{unsrtnat}
\bibliography{references}

\end{document}